\documentclass[letterpaper]{article}
\usepackage[preprint]{rcva-preprint}
\usepackage[hyphens]{url}
\usepackage{graphicx}
\usepackage{natbib}
\usepackage{caption}
\usepackage{algorithm}
\usepackage{algorithmic}
\usepackage{amsmath}
\usepackage{amssymb}
\usepackage{booktabs}
\usepackage{xcolor}
\usepackage{listings}
\title{RCVA: Reality-Consistent Visual Augmentation for Trajectory-Compatible \\
Task Transfer and Instruction Grounding in VLA Models}
\author{
Shijie Zhou\textsuperscript{1,2}\quad
Zhuoxin Liu\textsuperscript{1,2}\quad
Bin Zhu\textsuperscript{3}\quad
Jingjing Chen\textsuperscript{1,2}\corresponding\quad
Yu-Gang Jiang\textsuperscript{1,2}
}
\affiliations{
\textsuperscript{1}Institute of Trustworthy Embodied AI, Fudan University\\
\textsuperscript{2}Shanghai Key Laboratory of Multimodal Embodied AI\\
\textsuperscript{3}Singapore Management University\\
{\ttfamily\small \{zhousj24, zhuoxinliu24\}@m.fudan.edu.cn, binzhu@smu.edu.sg}\\
{\ttfamily\small \{chenjingjing, ygj\}@fudan.edu.cn}
}
\begin{document}

\maketitle

\begin{abstract}
Vision-language-action (VLA) models have achieved strong performance in robotic manipulation, yet adapting them to new tasks remains constrained by costly real-world demonstrations. We introduce trajectory-compatible instruction generalization, leveraging knowledge-rich image editing foundation models to transform observations and instructions for target tasks while preserving action trajectories. However, directly applying such models suffers from physically inconsistent interactions and synthetic-to-camera appearance gaps, while VLA policies often struggle to ground instructions in unseen multi-object configurations with competing visual targets. We propose Reality-Consistent Visual Augmentation (RCVA), a unified framework that combines trajectory-preserving demonstration synthesis, physics- and domain-consistent observation refinement, and Decoupled Contrastive Instruction Grounding (DCIG) to generate realistic demonstrations and improve instruction grounding capability in cluttered scenes. Real-robot experiments show that RCVA transfers $\pi_0$, $\pi_{0.5}$, and OpenVLA-OFT from one source task to three novel object-conditioned tasks without real target-task demonstrations, achieving average single-object success rates above 70\%. In cluttered triplet-object scenes, DCIG substantially improves target-object grounding and task completion for both $\pi_{0.5}$ and OpenVLA-OFT, raising success rates from 34.7\%/16.7\% to 87.5\%/75.0\% and discrimination accuracy from 50.0\%/33.3\% to 100\%/88.9\%, respectively.

\end{abstract}

\section{Introduction}

\begin{figure}[!t]
  \centering
  \includegraphics[width=\columnwidth]{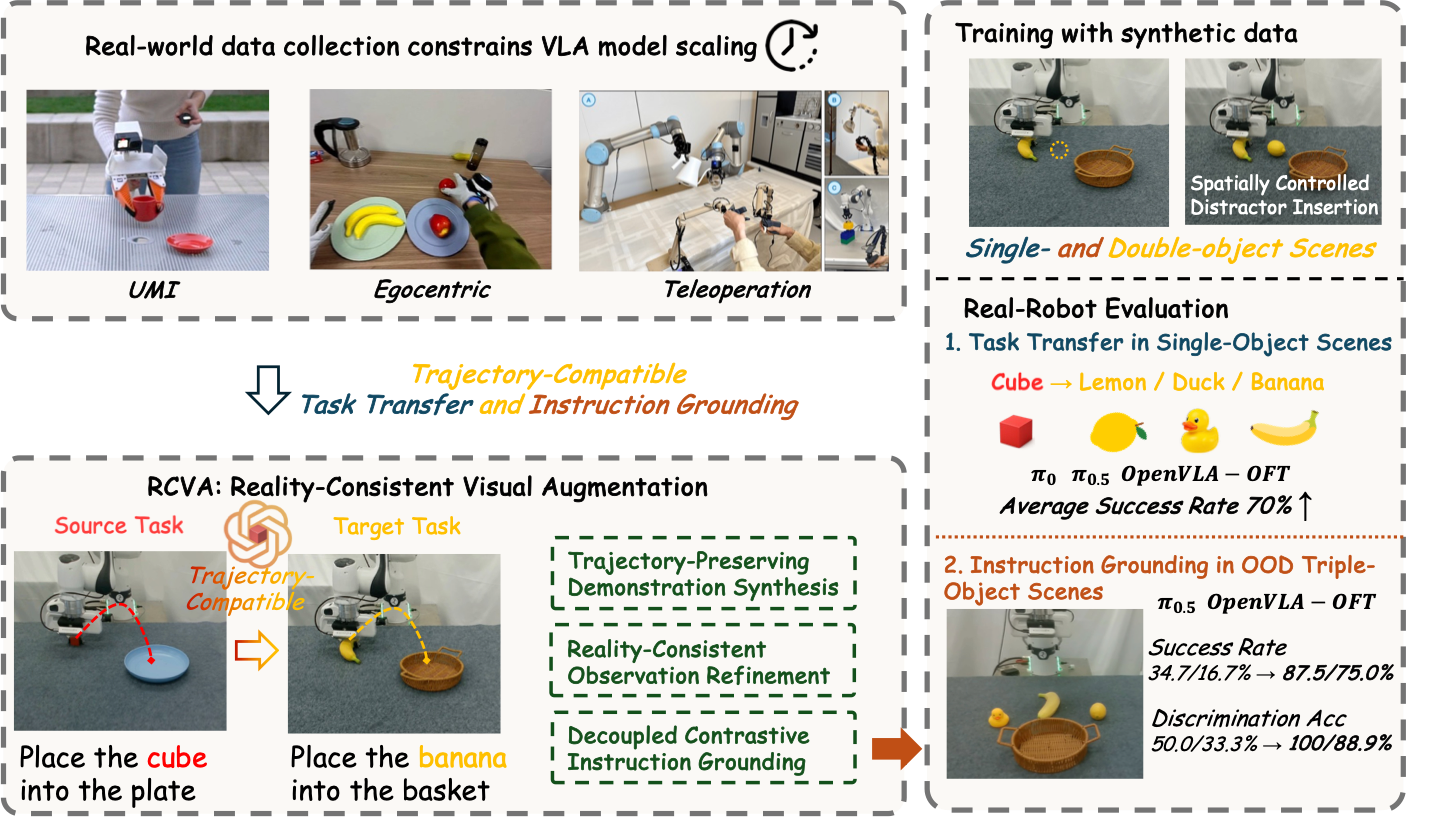}
  \caption{Overview of RCVA for trajectory-compatible instruction generalization. Collecting real-world demonstrations is expensive and limits VLA scaling. RCVA reuses existing source trajectories to synthesize object-conditioned target demonstrations by transforming observations and instructions while preserving the original actions.
  }
  \label{fig:main}
\end{figure}

Vision-language-action (VLA) models have shown increasingly strong capabilities in language-conditioned robotic manipulation~\cite{black2024pi_0, intelligence2025pi_, kim2024openvla}. As shown in Fig.~\ref{fig:main}, their progress has been driven largely by the increasing scale and diversity of real-world demonstrations collected through teleoperation~\cite{wu2024gello,fu2024mobile}, egocentric recording~\cite{zheng2026egoscale} and universal manipulation interface~\cite{chi2024universal}. Nevertheless, collecting physical demonstrations remains expensive: each new object, scene configuration, or instruction typically requires additional robot operation, human supervision, and wall-clock time. This bottleneck limits the practical adaptation of VLA policies in the real world. 

In this paper, we investigate whether existing robot demonstrations for a source task can be reused for a new object-conditioned task by modifying its visual observations and language instruction while retaining the original actions. We refer to this setting as trajectory-compatible object-conditioned transfer. A target task is trajectory-compatible when it preserves the interaction structure of the source task and the original end-effector trajectory remains a valid solution after the task-relevant entities are replaced, as shown in Fig.~\ref{fig:main}. Recent image-editing foundation models, such as GPT-image-2~\cite{openai2026gptimage2}, provide a promising mechanism for such transfer. Their strong instruction following and unified editing capabilities make it possible to replace manipulated objects and destinations without relying on task-specific detectors, segmentation models, or manually specified inpainting masks~\cite{brooks2023instructpix2pix}. However, directly using observations generated by full-image reconstruction-based editing for VLA training introduces three important challenges. First, the generated scene may contradict the preserved action trajectory. For instance, objects can float above the table, intersect with the robot or change identity across the interaction. Second, full-image reconstruction may introduce generation-specific textures and appearance statistics, creating a domain gap between synthetic observations and real robot-camera inputs. Third, even visually plausible demonstrations may fail to produce reliable instruction following. In unseen multi-object configurations with competing visual targets, a policy can exploit visual or trajectory shortcuts while under-attending to the object specified by language~\cite{zhou2025libero, IGAR}.

To address these challenges, we propose Reality-Consistent Visual Augmentation (RCVA), a unified framework for transferring VLA policies to trajectory-compatible target tasks without collecting real target-task demonstrations. RCVA first performs trajectory-preserving demonstration synthesis, replacing anchor objects with target objects specified by visual reference. It can further introduce spatially controlled distractors, creating multi-object observations without modifying the original action supervision. The generated observations are then refined by two complementary modules. A physics-consistency filter rejects generations that contradict the support, contact, identity, or task-stage relations implied by the original source trajectory, and a domain-consistency module performs edit-to-real domain alignment, reducing global appearance differences between generated images and robot-camera observations. DCIG constructs structured counterfactual instructions according to interaction stages and trains an auxiliary instruction–observation compatibility head. During training, the auxiliary objective guides the VLM backbone to learn instruction-relevant visual representations, while its gradients are decoupled from the action module, preventing counterfactual instructions from directly supervising action prediction. The auxiliary head is discarded during inference, introducing no additional computational cost.

We evaluate RCVA through real-robot experiments with three representative VLA architectures, including OpenVLA-OFT~\cite{kim2024openvla,kim2025fine}, $\pi_0$~\cite{black2024pi_0}, and $\pi_{0.5}$~\cite{intelligence2025pi_}. Starting from source-task demonstrations of ``place the red cube into the plate'', RCVA transfers policies to three target tasks involving a lemon, yellow duck, and banana placed into a basket. In the single-object setting, all three architectures achieve average success rates above 70\% without real demonstrations for the target tasks. To investigate the performance gap between synthetic and real data and their complementary effects, we additionally collect real banana-task trajectories and compare different real-to-synthetic mixtures under a fixed data budget. Mixed training improves $\pi_{0.5}$ and OpenVLA-OFT over their real-only baselines by 9.4 and 15.6 percentage points, respectively, indicating that synthetic observations provide useful visual and geometric diversity.

We further evaluate instruction grounding in an out-of-distribution setting containing three candidate objects. Policies are trained either on single-object observations or on distractor-augmented two-object observations and are then evaluated on object-specific instructions in three-object scenes. Distractor augmentation improves robustness for all three architectures, but exposure to clutter alone remains insufficient for reliable target selection. Adding DCIG increases the success rates of $\pi_{0.5}$ and OpenVLA-OFT from 34.7\% and 16.7\% to 87.5\% and 75.0\%, respectively, while improving target-object discrimination accuracy from 50.0\% and 33.3\% to 100\% and 88.9\%. 

We also demonstrate that the performance gains from DCIG are accompanied by stronger target-specific grounding and greater reliance on the specified visual evidence for action prediction. We also observe clear architectural differences: under the evaluated settings, $\pi_0$ is more effective at fitting in-distribution trajectory patterns, whereas $\pi_{0.5}$ and OpenVLA-OFT exhibit stronger instruction-conditioned generalization as scene complexity increases.

Our main contributions are as follows:
\begin{itemize}
    \item We formulate trajectory-compatible object-conditioned transfer, in which existing robot demonstrations are reused for target tasks that preserve the action and interaction structure of the source trajectory, and introduce RCVA as a unified solution.
    
    \item We propose reality-consistent demonstration refinement together with DCIG, addressing interaction inconsistency, synthetic-to-camera appearance mismatch, and weak instruction grounding issues.
    
    \item We conduct real-robot evaluation across three VLA architectures, demonstrating target-task transfer without real target-task demonstrations and analyzing the impact of synthetic data and instruction grounding through quantitative and visual evaluations.

\end{itemize}

\section{Related Work}

\noindent{\bf Generative Data Augmentation for Robot Learning. }
Generative image models offer a scalable alternative to collecting demonstrations in every target setting. Prior work edits robot observations through semantic retargeting, text-guided inpainting, controllable scene variation, foreground-preserving background generation, constrained editing, or target-scene adaptation~\cite{chen2023genaug,yu2023scaling,chen2025semantically,yuan2025roboengine,pakdamansavoji2025improving,huang2026robotic}. Image editing has also been used at inference time for visual subgoal generation and observation intervention~\cite{black2024zero,hancock2025run}. While these studies establish the value of generative visual diversity, they mainly target specific editing pipelines, scene variations, or visual robustness. RCVA instead integrates end-to-end image editing foundation models into VLA training for novel object-conditioned transfer, while preserving action trajectories and addressing physical plausibility, edit-to-real consistency, and instruction grounding.

\begin{figure*}[t]
  \centering
  \includegraphics[width=\textwidth]{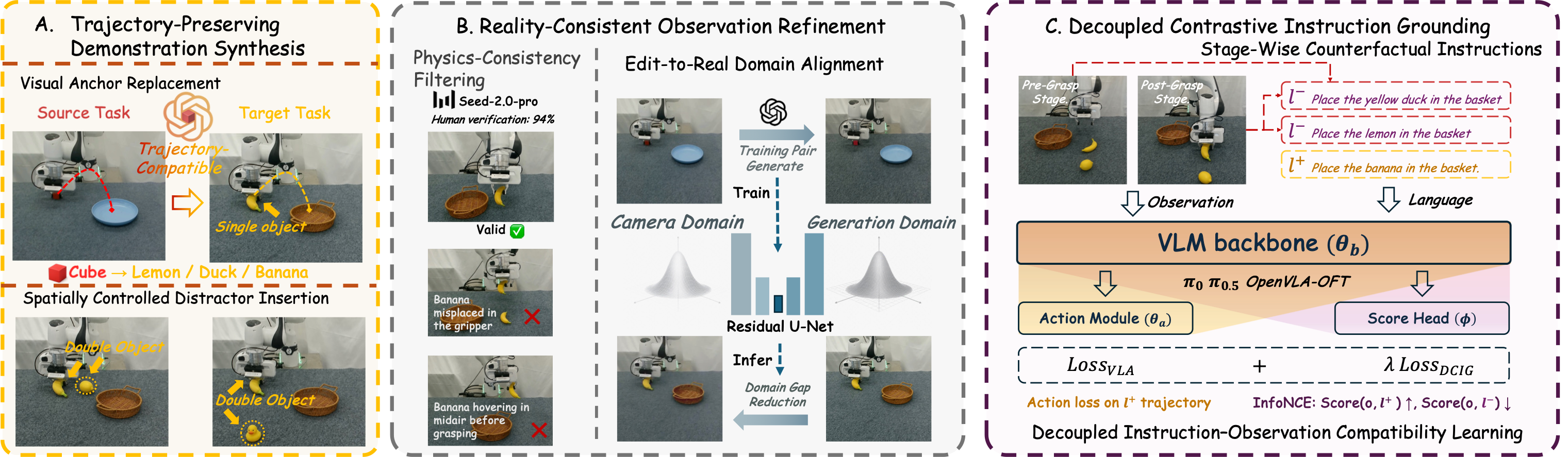}
  \caption{Overview of RCVA. (A) Trajectory-preserving synthesis replaces visual anchors to construct single-object demonstrations and further inserts controlled distractors to construct double-object demonstrations, while retaining the original actions. (B) Reality-consistent refinement filters physically implausible generations and aligns edited observations with the robot-camera domain. (C) DCIG uses stage-wise counterfactual instructions to learn instruction--observation compatibility while preventing the contrastive objective from directly updating the action decoder.}
  \label{fig:method}
\end{figure*}

\noindent{\bf Generalization and Instruction Grounding in VLA Models. }
Large-scale VLA models learn broad manipulation capabilities from diverse robot trajectories. Representative examples include the flow-matching $\pi_0$ policy~\cite{black2024pi_0}, its open-world successor $\pi_{0.5}$~\cite{intelligence2025pi_}, and OpenVLA-OFT, which improves adaptation through continuous action prediction, action chunking, and parallel decoding~\cite{kim2025fine}. Despite these advances, transfer to novel object-conditioned tasks remains sensitive to data coverage and visual--language alignment, especially when multiple plausible targets appear. Prior work improves VLA grounding through auxiliary objectives or explicit spatial cues. ReconVLA uses target-region reconstruction~\cite{song2026reconvla}, SpatialVLA strengthens spatial representations with 3D position encoding and adaptive action grids~\cite{qu2025spatialvla}, and other methods rely on visual prompts, target boxes, spatial masks, or structured scene graphs~\cite{yu2025point,yang2026hivla,tang2026decoupling,huang2026graphcot}. Such approaches often require additional annotations, perception modules, or structured inputs. Counterfactual methods instead probe language sensitivity: CAST introduces counterfactual language and action labels~\cite{glossop2025cast}, while LIBERO-CF exposes visual--action shortcuts and applies inference-time guidance based on language-conditioned and language-free predictions~\cite{fang2026vision}. RCVA combines controlled multi-object augmentation with Decoupled Contrastive Instruction Grounding (DCIG). Structured counterfactual instructions supervise an auxiliary instruction--observation compatibility head, which is discarded after training and adds no deployment overhead beyond the base VLA. Because its contrastive objective excludes the action decoder, DCIG avoids directly optimizing the action decoder with counterfactual instructions, reducing the risk of corrupting action supervision.

\section{Method}

\subsection{Problem Formulation}

Let $\mathcal{D}^{s}=\{\tau_i^{s}\}_{i=1}^{N}$ denote successful demonstrations from a source task, where $\tau_i^{s}=(\mathbf{o}^{i,s},\mathbf{a}^{i},\ell^{i,s})$ contains observations, actions, and the source instruction. We consider trajectory-compatible target object-conditioned tasks with different visual and semantic conditions, where task-relevant entities can be replaced while preserving the grasping correspondence encoded by the source trajectory. Specifically, let $p_s^g$ and $p_{tgt}^g$ denote the gripper closing centers when interacting with the source and target entities, respectively. The replacement is trajectory-compatible when
\begin{equation}
\|p_s^g-p_{tgt}^g\|_2<\epsilon_g,
\end{equation}
indicating that the original end-effector trajectory remains valid across variations in object appearance, shape, and size.

Given a target specification $\rho^{tgt}$ (text or reference image) and instruction $\ell^{tgt}$, RCVA transforms each source demonstration into a synthetic target demonstration:
\[
\widetilde{\tau}_i^{tgt}=(\widetilde{\mathbf{o}}^{i,tgt},\mathbf{a}^{i},\ell^{tgt}),
\]
where only the observation and instruction are adapted to the target task while the original action trajectory is preserved. The synthesized demonstrations are used to train the policy:
\begin{equation}
\pi_{\theta}(\mathbf{a}_{t:t+H}^{i}\mid\widetilde{\mathbf{o}}_{\leq t}^{i,tgt},\ell^{tgt}).
\end{equation}

RCVA aims to transfer VLA policies from source tasks to trajectory-compatible object-conditioned tasks without collecting real demonstrations for each target task.

\subsection{RCVA Overview}
RCVA is a unified framework for adapting VLA policies to new object-conditioned tasks without collecting additional real demonstrations. As illustrated in Fig.~\ref{fig:method}, RCVA consists of three components. First, trajectory-preserving demonstration synthesis modifies task-relevant visual entities and introduces controlled distractors while retaining the original action trajectories. Second, reality-consistent observation refinement removes physically implausible generations and aligns synthesized observations with the robot-camera domain. Third, decoupled contrastive instruction grounding constructs stage-wise counterfactual instructions and optimizes an auxiliary instruction--observation compatibility objective alongside the native VLA objective. Together, these components produce realistic target-task demonstrations and strengthen instruction-conditioned object discrimination without altering the original VLA inference path.

\subsection{Trajectory-Preserving Demonstration Synthesis}

\noindent{\bf Visual-Anchor Replacement. }
We define the task-relevant objects in the source demonstration as visual anchors. These include the manipulated object and its destination. For example, in the instruction “place the red cube into the plate,” the red cube and plate are the object and destination anchors, respectively. Conditioned on a text- or image-based target specification $\rho^{tgt}$, the image editor replaces the visual anchors while preserving their spatial roles and temporal interactions with the robot. In Fig.~\ref{fig:method}A, the red cube and plate are replaced by a banana and basket, respectively, and the instruction is relabeled accordingly. Replacing only the source anchors produces single-object scenes, where each observation contains one task-relevant manipulated object.

\noindent{\bf Spatially controlled distractor insertion.} Single-object scenes do not require the policy to distinguish among multiple targets. We therefore construct double-object scenes by adding a distractor object. A spatial marker is placed at a feasible tabletop location, and the marked observation with a distractor specification is provided to the image editing model. The distractor is inserted without modifying the instruction or demonstrated trajectory.

\subsection{Reality-Consistent Observation Refinement}

As illustrated in Fig.~\ref{fig:method}B, although the edited observations preserve the intended target-task semantics, individual frames may remain unsuitable for policy training due to physical inconsistencies and a synthetic-to-camera appearance domain gap. RCVA therefore introduces physics-consistency filtering followed by edit-to-real domain alignment.


\noindent{\bf Physics-Consistency Filtering. }
As shown on the left of Fig.~\ref{fig:method}B, We infer the interaction stage from the recorded gripper state and distinguish between pre-grasp and post-grasp phases. The edited observation, target instruction, and interaction stage are provided to a multimodal large language model Seed-2.0-Pro ~\cite{seed2026seed2}. The model evaluates whether the generated observation is consistent with the recorded interaction. Before grasping, for example, the target object should remain supported by the tabletop rather than appearing in the gripper. Frames containing unsupported objects, object–robot clipping, duplication, ghosting, missing entities, or stage-inconsistent spatial relations are rejected. Accepted observations retain their original action labels. Manual verification shows that the MLLM achieves 94\% precision in identifying invalid samples, validating its effectiveness for automated physical-consistency filtering.

\noindent{\bf Edit-to-Real Domain Alignment. }
As shown on the right of Fig.~\ref{fig:method}B, 
the editing model generates the full observation, causing even unchanged regions to inherit generation-specific textures and low-level appearance statistics. We use a lightweight residual U-Net $\mathcal{U}_{\eta}$ to correct the synthetic-to-camera appearance gap:
\begin{equation}
\widetilde{\mathbf{o}}_{t}^{i,\mathrm{tgt}}
=\operatorname{clip}\!\left(
\widehat{\mathbf{o}}_{t}^{i,\mathrm{tgt}}
+\mathcal{U}_{\eta}\!\left(\widehat{\mathbf{o}}_{t}^{i,\mathrm{tgt}}\right),0,1
\right),
\label{eq:domain_alignment}
\end{equation}
where $\mathcal{U}_{\eta}(\widehat{\mathbf{o}}_{t}^{i,\mathrm{tgt}})$ denotes the frame-specific pixel-wise residual predicted by the shared U-Net, and $\widetilde{\mathbf{o}}_{t}^{i,\mathrm{tgt}}$ is the camera-aligned observation. The residual correction is clipped element-wise to maintain the valid normalized RGB range.

Directly paired generated and real target-task observations are unavailable. We therefore construct approximately aligned training pairs through round-trip editing. Given a real robot-camera observation $\mathbf{o}_{t}^{\mathrm{cam}}$, we first change the source anchor from red to blue and then edit it back to red:

\begin{equation}
\mathbf{o}_{t}^{\mathrm{gen}}
=G_{\phi}\!\left(
G_{\phi}\!\left(\mathbf{o}_{t}^{\mathrm{cam}},\text{red}\!\rightarrow\!\text{blue}\right),
\text{blue}\!\rightarrow\!\text{red}
\right).
\label{eq:round_trip_edit}
\end{equation}
The resulting image approximately preserves the original scene geometry while exhibiting the low-level artifacts introduced by the editor. Given an anchor-region mask $\mathbf{m}_{t}$, where masked pixels take value one, we optimize
\begin{equation}
\mathcal{L}_{\mathrm{align}}
=
\left\|
(1-\mathbf{m}_{t})\odot
\left[
\mathbf{o}_{t}^{\mathrm{gen}}
+\mathcal{U}_{\eta}\!\left(\mathbf{o}_{t}^{\mathrm{gen}}\right)
-\mathbf{o}_{t}^{\mathrm{cam}}
\right]
\right\|_{1}.
\label{eq:alignment_loss}
\end{equation}
The anchor region is excluded because round-trip editing may not reproduce its exact original appearance. This encourages the U-Net to learn object-agnostic corrections to global appearance statistics rather than reconstructing a particular object. At inference time, the mask is not required, where the learned residual correction is applied directly to each synthesized observation.


\subsection{Decoupled Contrastive Instruction Grounding}
Positive-only training may allow a VLA policy to rely on familiar visual configurations or action patterns rather than the instruction~\cite{song2026reconvla, IGAR, zhou2025libero}. Such shortcuts are exposed in scenes with multiple visually similar objects. DCIG mitigates this issue through stage-wise counterfactual instructions and an auxiliary instruction--observation compatibility objective, improving instruction-grounded object selection.

\noindent{\bf Stage-Wise Counterfactual Instructions. }
As illustrated in Fig.~\ref{fig:method}C, the positive instruction is $\ell^{+}=$ ``place the banana in the basket,'' while the lemon acts as a visible distractor. Before grasping, both visible objects remain physically feasible targets, so using the lemon instruction as a negative would be ambiguous. We therefore construct the pre-grasp counterfactual instruction with an object absent from the scene, e.g., $\ell^{-}=$ ``place the yellow duck in the basket.'' After the banana has been grasped, the manipulated object is established by the observation, making $\ell^{-}=$ ``place the lemon in the basket'' a valid counterfactual instruction. In both stages, positive and negative samples share the same observation and action supervision and differ only in language.

\noindent{\bf Decoupled Instruction--Observation Compatibility Learning. }
We decompose a VLA model into a vision--language backbone $f_{\theta_b}$ and an architecture-specific action module $d_{\theta_a}$. 
A lightweight compatibility score head $g_{\phi}$ is attached to pooled backbone representation:
\begin{equation}
\mathbf{h}_{t}^{\pm}=\operatorname{Pool}\!\left(f_{\theta_b}\!\left(\widetilde{\mathbf{o}}_{\leq t},\ell^{\pm}\right)\right), \qquad s_{t}^{\pm}=g_{\phi}\!\left(\mathbf{h}_{t}^{\pm}\right),
\label{eq:compatibility_score}
\end{equation}
where larger scores indicate stronger instruction--observation compatibility. DCIG adopts a single-negative variant of the InfoNCE objective:
\begin{equation}
\mathcal{L}_{\mathrm{DCIG}}=-\frac{1}{B}\sum_{i=1}^{B}\log\frac{\exp\!\left(s_i^{+}/\tau_c\right)}{\exp\!\left(s_i^{+}/\tau_c\right)+\exp\!\left(s_i^{-}/\tau_c\right)},
\label{eq:dcig}
\end{equation}
where $\tau_c$ is the contrastive temperature. This objective encourages higher compatibility scores for correct instructions than for their counterfactual counterparts, while action supervision is applied only to positive pairs. For each positive observation--instruction pair, the native VLA objective is:
\begin{equation}
\mathcal{L}_{\mathrm{VLA}}=\frac{1}{B}\sum_{i=1}^{B}\mathcal{L}_{\mathrm{act}}\!\left(d_{\theta_a}\!\left(f_{\theta_b}\!\left(\widetilde{\mathbf{o}}_{\leq t}^{i,tgt},\ell_i^{+}\right)\right),\mathbf{a}_{t:t+H}^{i}\right),
\label{eq:vla_loss}
\end{equation}
where $\mathcal{L}_{\mathrm{act}}$ is the native training objective of the underlying VLA. The complete objective is
\begin{equation}
\mathcal{L}=\mathcal{L}_{\mathrm{VLA}}+\lambda\mathcal{L}_{\mathrm{DCIG}}.
\label{eq:total_loss}
\end{equation}
Because the compatibility branch shares $f_{\theta_b}$ with the policy but excludes $d_{\theta_a}$ from its computation path, the two objectives induce the following updates:
\begin{equation}
\begin{aligned}
\nabla_{\theta_b}\mathcal{L}
&=\nabla_{\theta_b}\mathcal{L}_{\mathrm{VLA}}
+\lambda\nabla_{\theta_b}\mathcal{L}_{\mathrm{DCIG}},\\
\nabla_{\theta_a}\mathcal{L}
&=\nabla_{\theta_a}\mathcal{L}_{\mathrm{VLA}},
\qquad
\nabla_{\phi}\mathcal{L}
=\lambda\nabla_{\phi}\mathcal{L}_{\mathrm{DCIG}}.
\end{aligned}
\label{eq:gradient_paths}
\end{equation}
Thus, DCIG improves the shared vision--language representation but never serves as action-training targets. At deployment, the compatibility score head and counterfactual branch are discarded, preserving the original VLA inference procedure without additional runtime computation.

\section{Experiments}

We evaluate RCVA through real-robot experiments with three representative VLA architectures: $\pi_0$, $\pi_{0.5}$, and OpenVLA-OFT. Our experiments address four questions:
\begin{itemize}
    \item Can trajectory-preserving synthesis transfer a source policy to new object-conditioned tasks without real target-task demonstrations?
    \item How do physics-consistency filtering and edit-to-real domain alignment affect policy performance?
    \item Can synthetic demonstrations complement real demonstrations under a fixed training-data budget?
    \item Do distractor objects and DCIG improve instruction-conditioned object selection in cluttered out-of-distribution scenes?
\end{itemize}

We consider three evaluation settings. Single-object setting contains only the instructed target object and Double-object setting additionally contains one distractor object. Triple-object contains two extra distractor objects and serves as an out-of-distribution evaluation for policies trained on single- or double-object demonstrations. Since the triple-object setting requires the policy to select the instructed target before executing the trajectory, it provides a direct evaluation of instruction grounding.


\begin{figure}[!t]
  \centering
  \includegraphics[width=\columnwidth]{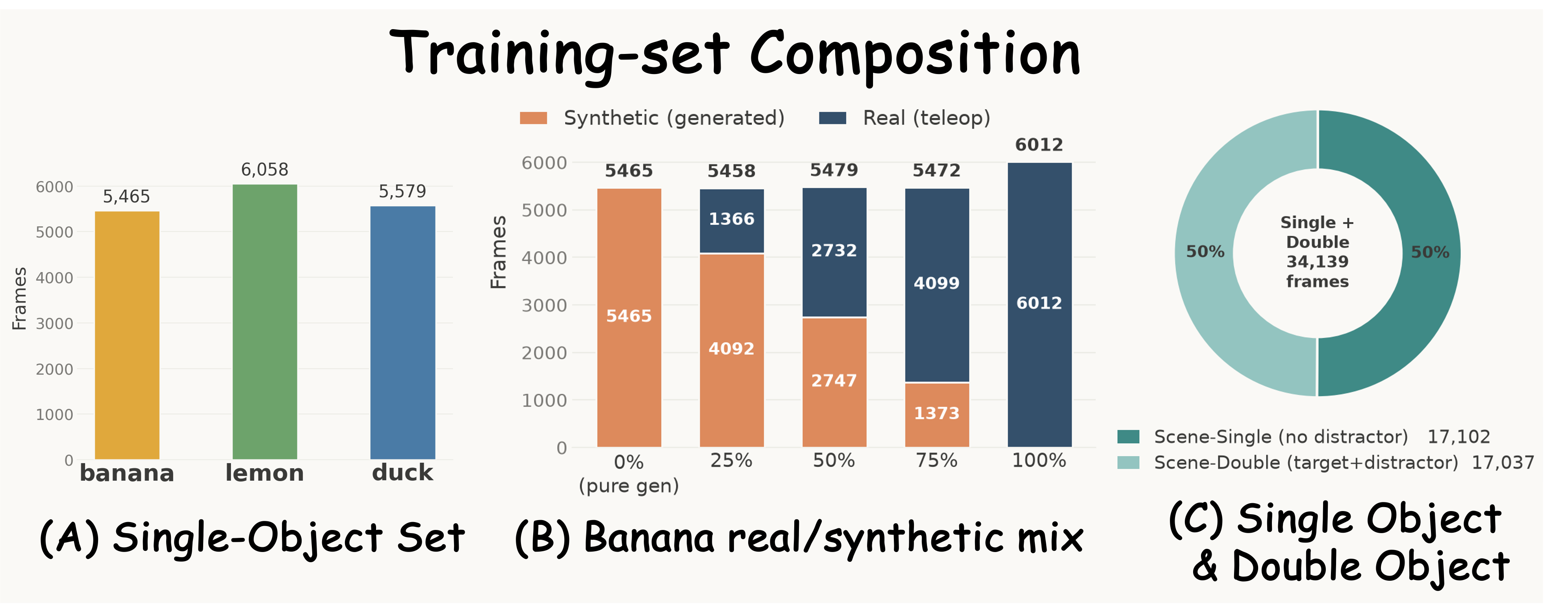}
  \caption{Training-data composition for the real-robot experiments. (A) Retained synthetic samples after physics-consistency filtering. (B) Synthetic-to-real mixtures for the banana task. (C) Single-object and distractor-augmented double-object samples used for triple-object evaluation.}
  \label{fig:data}
\end{figure}

\subsection{Experimental Setup}
\noindent{\bf Dataset Composition. } We begin with 150 real source-task episodes of placing a red cube into a plate. Visual observations are temporally subsampled for editing, while continuous action trajectories are preserved at the original control frequency. RCVA transforms these demonstrations into three target tasks: placing a lemon, yellow duck, or banana into a basket. The MLLM-based physics-consistency filter rejects approximately 10\% of samples, which are removed before training; Fig.~\ref{fig:data}A reports the retained samples. Component ablations and synthetic-to-real comparisons are conducted primarily on the banana task, whose curved and asymmetric geometry provides a more challenging test of trajectory-compatible instruction generalization. We additionally collect an equal-sized set of real banana demonstrations and construct training sets with different real-to-synthetic ratios under a fixed frame budget (Fig.~\ref{fig:data}B). For triple-object evaluation, a multi-task policy is trained on single-object demonstrations and distractor-augmented double-object counterparts, with the training composition summarized in Fig.~\ref{fig:data}C.

\noindent{\bf Evaluation Protocol. } 
For the single-object setting, we evaluate trajectory quality under diverse object and basket initializations. We test 12 grasping positions for the yellow duck and lemon tasks, and 16 positions for the more challenging banana task. Trials are scored using a normalized scheme: 0 for failure, 0.5 for successful grasping and transport near the basket but failed release, and 1 for successful placement. For the triple-object setting, three objects are arranged in a row with varying orders and paired with object-specific instructions, yielding $3\times6=18$ trials per model. Unlike the single-object setting, this scenario requires target-object grounding under visual clutter; therefore, we use a stage-wise scoring scheme with scores of 0, 0.25, 0.5, 0.75, and 1 representing failure, approaching, grasping, transporting, and placing the instructed object, respectively. The target-object discrimination accuracy and success rates are computed from these normalized scores.

\noindent{\bf Real-World Setup.} Experiments are conducted using a Franka Research 3 equipped with a fixed third-person monocular camera. Real demonstrations are collected through SpaceMouse teleoperation. 


\subsection{Task Transfer in Single-Object Scenes}

In the single-object setting, each VLA is trained and evaluated separately on the three object-conditioned target tasks. We assess cross-task transfer, ablate physics-consistency filtering and edit-to-real domain alignment, and compare different real-to-synthetic data ratios while keeping the total number of training frames fixed.

\noindent{\bf Object-Conditioned Transfer Performance. }
As shown in Tab.~\ref{tab:task_success}, RCVA enables all three VLA architectures to transfer from the red-cube source task to the lemon, duck, and banana target tasks without real target-task demonstrations.
The three models achieve comparable average success rates, with $\pi_0$, $\pi_{0.5}$, and OpenVLA-OFT reaching 75.7\%, 75.0\%, and 72.6\%, respectively. Performance varies across target geometries. The compact lemon and yellow duck are generally easier than the curved and asymmetric banana, for which the preserved source trajectory provides a less direct geometric match. Nevertheless, all three policies achieve meaningful transfer performance, with $\pi_{0.5}$ obtaining the highest banana-task success rate of 75.0\%. These results demonstrate that existing robot trajectories can be effectively reused when the target object and destination remain compatible with the original interaction structure.

\begin{table}[t]
\centering
\small
\setlength{\tabcolsep}{4pt}
\begin{tabular}{lcccc}
\toprule
\textbf{Model} & \textbf{Lemon} & \textbf{Duck} & \textbf{Banana} & \textbf{Average} \\
\midrule
$\pi_0$       & 83.3 & 75.0 & 68.8 & \textbf{75.7} \\
$\pi_{0.5}$   & 66.7 & \textbf{83.3} & \textbf{75.0} & 75.0 \\
OpenVLA-OFT   & \textbf{91.7} & 66.7 & 59.4 & 72.6 \\
\bottomrule
\end{tabular}

\caption{Success rates (\%) in single-object setting.}
\label{tab:task_success}

\end{table}

\begin{table}[t]
\centering
\small
\setlength{\tabcolsep}{3pt}
\begin{tabular}{lccc}
\toprule
\textbf{Setting} & $\pi_0$ & $\pi_{0.5}$ & OFT \\
\midrule
Full RCVA
& \textbf{68.8}
& \textbf{75.0}
& \textbf{59.4} \\
w/o Domain Align.
& 40.6 (\textbf{$\downarrow$28.2})
& 28.1 (\textbf{$\downarrow$46.9})
& 56.3 ($\downarrow$3.1) \\
w/o Phys. Filter
& 62.5 ($\downarrow$6.3)
& 50.0 ($\downarrow$25.0)
& 28.1 (\textbf{$\downarrow$31.3}) \\
\bottomrule
\end{tabular}

\caption{Banana-task success rates (\%) under different ablation settings. $\downarrow$ indicates absolute percentage-point decreases from Full RCVA.}
\label{tab:banana_ablation}
\end{table}

\begin{figure}[!t]
  \centering
  \includegraphics[width=0.85\columnwidth]{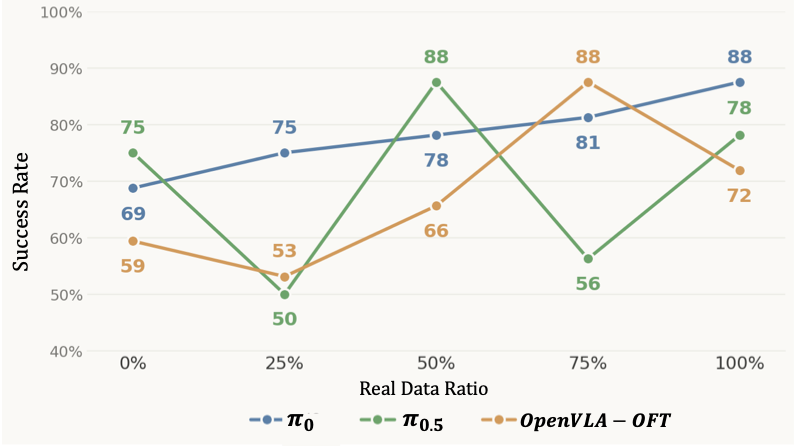}
  \caption{Banana task success rates across varying real-to-synthetic data ratios under a fixed frame budget, from RCVA-generated data only (0\%) to the real-only baseline (100\%) without RCVA processing.}
  \label{fig:real}
\end{figure}

\noindent{\bf Ablation Study.}
Tab.~\ref{tab:banana_ablation} evaluates physics-consistency filtering and edit-to-real domain alignment on the banana task. Removing either component reduces performance for all three models, indicating that semantic correctness alone is insufficient for effective policy training.
Domain alignment is particularly important for $\pi_0$ and $\pi_{0.5}$, causing drops of 28.2 and 46.9 percentage points when removed. In contrast, physics-consistency filtering has the largest effect on OpenVLA-OFT, whose success rate decreases by 31.3 percentage points. These results show that the two components address complementary failure modes, while the different ablation patterns further suggest that the three architectures respond differently to physical and appearance inconsistencies under the evaluated setting.

\noindent{\bf Synthetic-to-Real Data Composition.}
Fig.~\ref{fig:real} compares different real-to-synthetic ratios for the banana task while keeping the total number of training frames fixed. The three VLA architectures exhibit different responses to synthetic-to-real data composition. $\pi_0$ improves steadily as the proportion of real teleoperation data increases, suggesting a stronger preference for training distributions that closely match the real evaluation setting. In contrast, $\pi_{0.5}$ and OpenVLA-OFT achieve their highest success rates with 50\% and 75\% real data, respectively, and both outperform their corresponding real-only baselines. These results show that RCVA-generated demonstrations can complement, rather than merely replace, real data. Synthetic observations increase visual and geometric variation around the preserved trajectory, whereas real demonstrations provide precise target-specific grasp and release behavior. Their combination can therefore improve task coverage while retaining accurate physical supervision.


\begin{figure}[!t]
  \centering
  \includegraphics[width=\columnwidth]{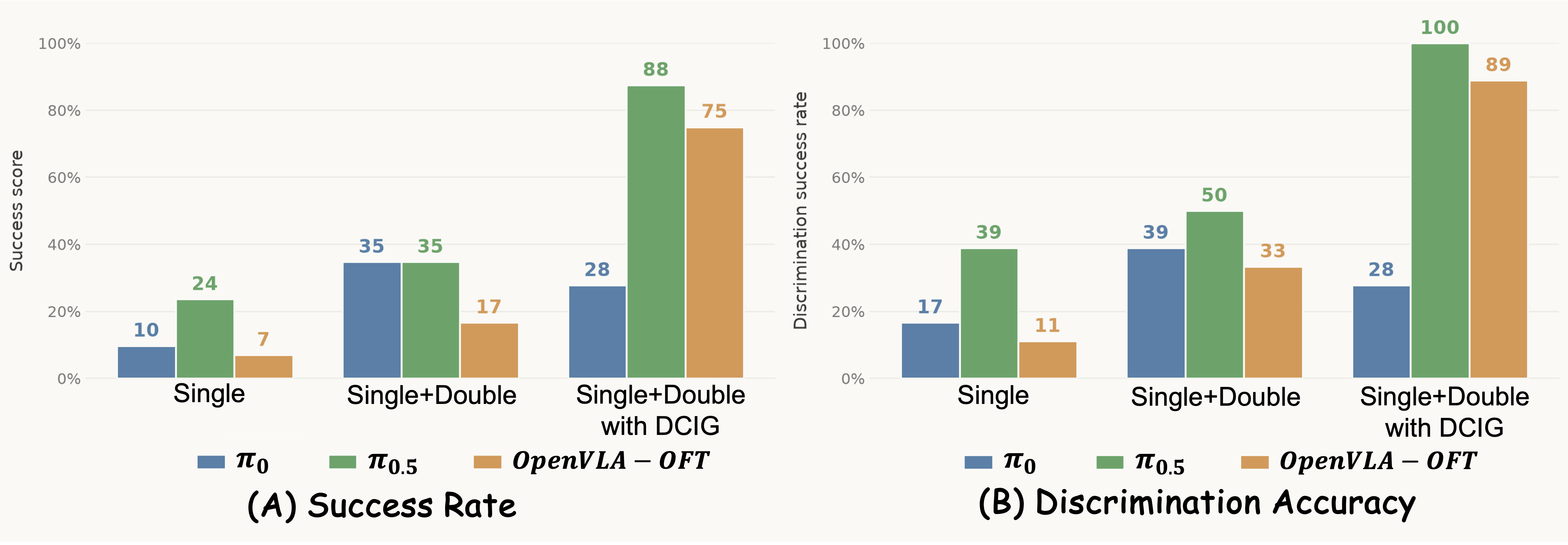}
  \caption{Success rates and target-object discrimination accuracy in the triple-object setting under single-object, double-object, and double-object+DCIG training.}
  \label{fig:triple}
\end{figure}

\subsection{Instruction Grounding in Triple-Object Scenes}

In the triple-object setting, a single multi-task VLA is trained on single-object demonstrations containing one task-relevant object and double-object demonstrations containing an additional distractor object. The resulting policies are evaluated in out-of-distribution scenes containing all three candidate objects. We assess the effect of DCIG, and analyze instruction-conditioned object discrimination and execution performance.

\noindent{\bf Quantitative Performance. }
As shown in Fig.~\ref{fig:triple}, augmenting single-object demonstrations with distractors to form double-object demonstrations improves both task completion and target-object discrimination for all three architectures in the triple-object evaluation. Adding DCIG further yields substantial gains for $\pi_{0.5}$ and OpenVLA-OFT: their success rates increase from 34.7\% and 16.7\% to 87.5\% and 75.0\%, while target-object discrimination accuracy rises from 50.0\% and 33.3\% to 100\% and 88.9\%, respectively. These results indicate that exposure to visual clutter alone is insufficient, and that counterfactual instructions together with decoupled instruction--observation compatibility learning can substantially strengthen semantic transfer across competing objects. By contrast, $\pi_0$ benefits more from the trajectory and clutter variation introduced by double-object training, while showing limited additional improvement from the proposed language-grounding objective.

\subsection{Instruction Grounding Analysis}

Beyond task-level performance, we analyze whether DCIG increases the policy’s use of instruction-relevant visual evidence. We use Instruction-to-Patch Attention Mapping (IPAM) as a qualitative diagnostic and Patch-to-Action Contribution Analysis (PACA) as a quantitative measure of target-region contribution.

\begin{figure}[t]
  \centering
  \includegraphics[width=\columnwidth]{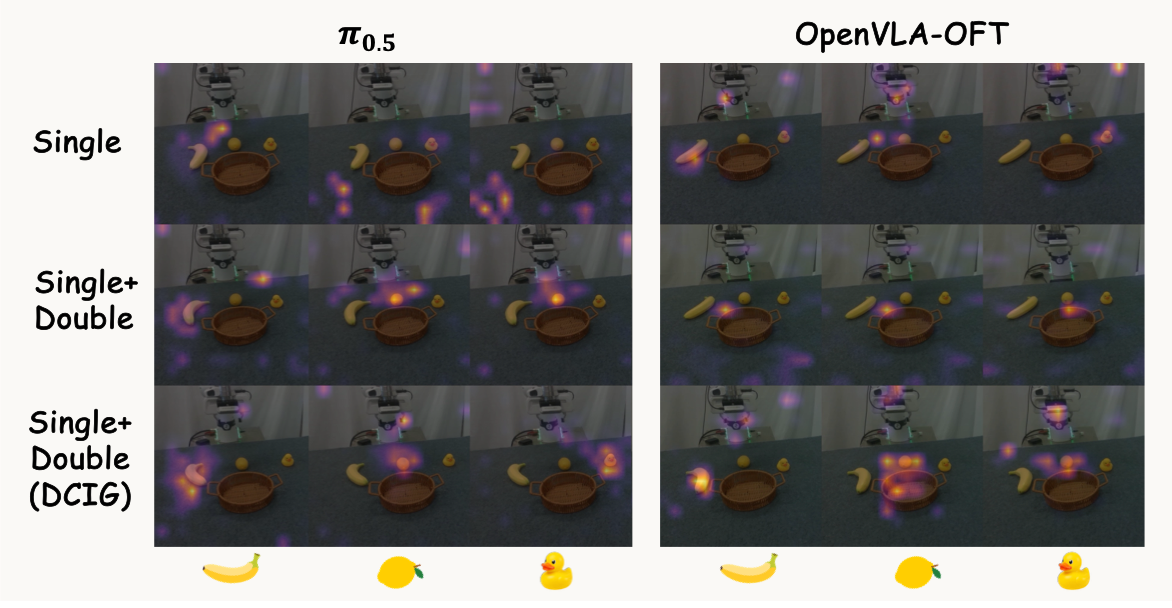}
  \caption{Instruction-to-Patch Attention Mapping in the triple-object scenes across VLA architectures and training settings. The object icons at the bottom indicate the target object specified by each instruction.}
  \label{fig:attention}
\end{figure}

\begin{figure}[!t]
  \centering
  \includegraphics[width=0.8\columnwidth]{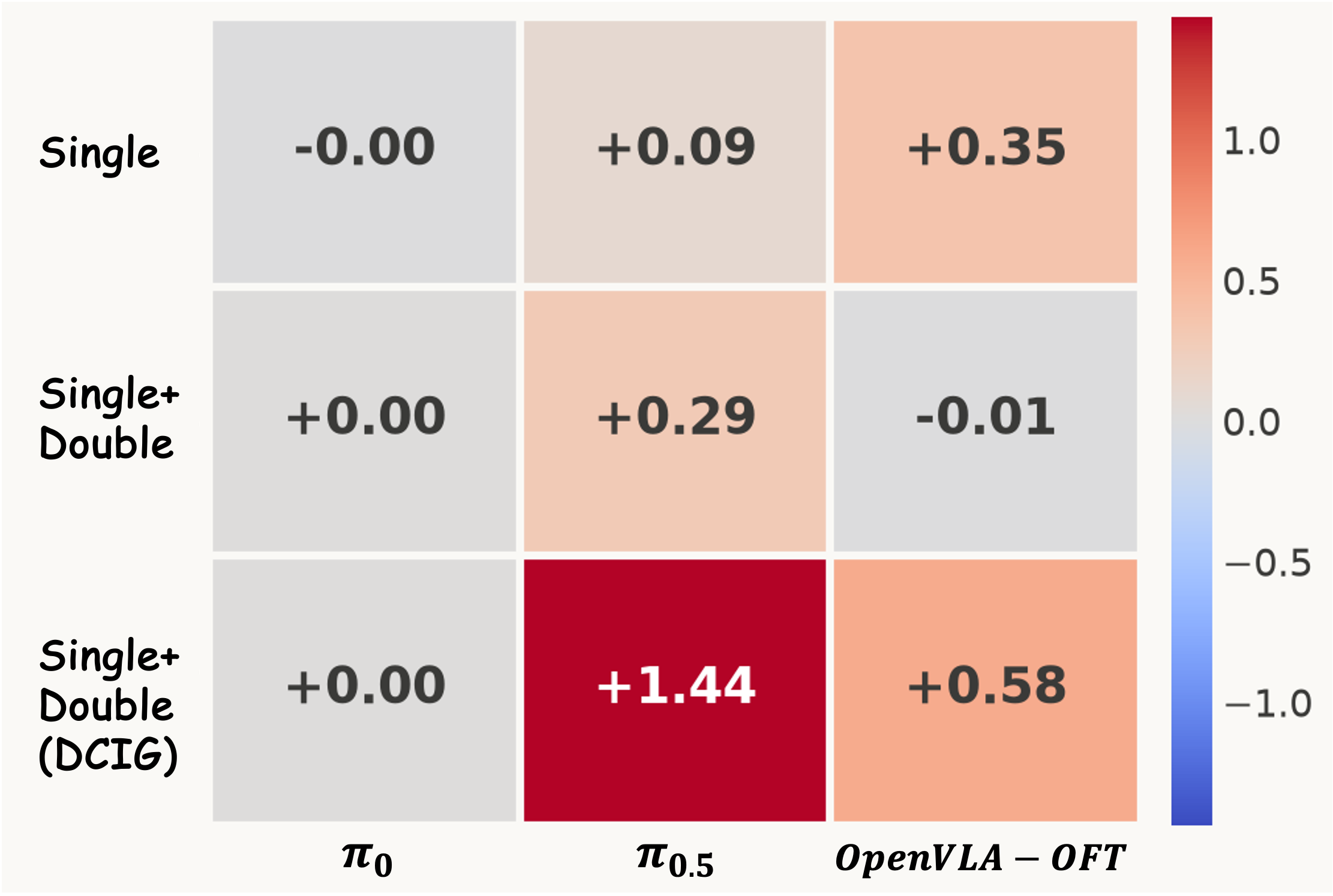}
  \caption{Patch-to-Action Contribution Analysis in the triple-object setting. The matrix reports target-region contribution enrichment, where higher values indicate stronger reliance on the instructed-object region for action prediction. DCIG achieves the largest gains for $\pi_{0.5}$ and OpenVLA-OFT.}
  \label{fig:matrix}
\end{figure}

\noindent{\bf Instruction-to-Patch Attention Mapping (IPAM). }
IPAM visualizes instruction grounding by measuring the attention between instruction tokens and visual patches. Given attention weights $A_{q,p}$ from instruction tokens $q$ to patches $p$, we compute the patch-level attention as
\begin{equation}
\bar{A}_{p}
=
\frac{1}{|\mathcal{Q}|}
\sum_{q\in\mathcal{Q}}A_{q,p},
\end{equation}
where $\mathcal{Q}$ denotes the instruction-token set. We aggregate attention maps from selected layers and heads, and visualize patches with high attention concentration.

\noindent{\bf Patch-to-Action Contribution Analysis (PACA). }
PACA measures how much each visual patch contributes to action prediction. Given patch contribution scores $c_p$, we normalize them across all patches:
\begin{equation}
w_p
=
\frac{c_p}{\sum_{p'}c_{p'}}.
\end{equation}
For the instructed-object region $\mathcal{R}$, we compute its contribution enrichment as
\begin{equation}
E_{\mathrm{abs}}
=
\frac{\sum_{p\in\mathcal{R}}w_p}{|\mathcal{R}|/P}.
\end{equation}
Here, the denominator represents the expected contribution under uniform attribution. $E_{\mathrm{abs}}>1$ indicates that the instructed object contributes more strongly to action prediction than expected from its image area.

\noindent{\bf Grounding Results. }
Fig.~\ref{fig:attention} and Fig.~\ref{fig:matrix} reveal distinct grounding behaviors across architectures. Consistent with the preceding results, $\pi_0$ appears to rely more strongly on fitting trajectory patterns within the training distribution, while exhibiting relatively weak instruction-conditioned attention and object-specific grounding. For $\pi_{0.5}$, double-object training improves target-related attention and action contribution, while DCIG further strengthens both. As shown in Fig.~\ref{fig:attention}, after applying DCIG, $\pi_{0.5}$ attends to the correct instructed object in all three cases, grounding the banana, lemon, and duck instructions to their corresponding image regions. Its PACA enrichment accordingly increases from $+0.29$ to $+1.44$. Interestingly, OpenVLA-OFT shows stronger target-region attention and action contribution under single-object training than under double-object training, even though double-object training yields better triple-object performance. This suggests that single-object training establishes object grounding but does not teach the policy to decode an appropriate target-directed trajectory from a multi-object visual context. By introducing a distractor, double-object training provides the contextual variation required for such trajectory decoding, although its object selectivity becomes substantially weaker. Consistent with Fig.~\ref{fig:attention} and our real-robot observations, the resulting policy tends to approach the middle object regardless of object ordering or instruction. DCIG largely resolves this ambiguity, restoring instruction-dependent grounding and increasing OpenVLA-OFT's target-region contribution from $-0.01$ to $+0.58$, together with substantial gains in target-object discrimination and task completion.

\section{Conclusion}

We have presented RCVA, a unified framework for transferring VLA policies to novel object-conditioned tasks without collecting real target-task demonstrations. RCVA combines trajectory-preserving visual augmentation with physics-consistency filtering, edit-to-real domain alignment, and Decoupled Contrastive Instruction Grounding. Real-robot experiments across $\pi_0$, $\pi_{0.5}$, and OpenVLA-OFT demonstrate effective single-object transfer, complementary benefits from synthetic and real demonstrations, and improved generalization to cluttered multi-object scenes. In particular, DCIG substantially strengthens instruction-conditioned object discrimination for $\pi_{0.5}$ and OpenVLA-OFT, with attention and contribution analyses confirming greater reliance on instruction-specified target regions. These results highlight the potential of reality-consistent augmentation for expanding VLA task coverage to broader manipulation scenarios, while also showing that trajectory reuse remains limited to target tasks whose geometry and interaction structure are compatible with the source demonstrations.

\bibliography{aaai2027}
\clearpage
\appendix
\setcounter{secnumdepth}{2}
\renewcommand{\thesection}{\Alph{section}}
\section*{Supplementary Material}
\lstset{ basicstyle=\fontsize{7pt}{8.4pt}\selectfont\ttfamily, backgroundcolor=\color{black!4}, breaklines=true, breakatwhitespace=true, breakindent=0pt, columns=fixed, basewidth=0.50em, keepspaces=true, tabsize=2, showstringspaces=false, linewidth=\columnwidth, resetmargins=true, frame=none, xleftmargin=0pt, xrightmargin=0pt, framexleftmargin=3pt, framexrightmargin=3pt, framextopmargin=4pt, framexbottommargin=4pt, aboveskip=5pt, belowskip=8pt }

\section{Supplementary Overview}

This document provides implementation and evaluation details that complement the main paper.  We first describe the complete observation-synthesis and refinement pipeline, including the prompts used by its foundation-model components.  We then specify how edited video frames are paired with the original high-frequency actions, give architecture-specific training details for $\pi_0$, $\pi_{0.5}$, and OpenVLA-OFT, and describe the final implementation of Decoupled Contrastive Instruction Grounding (DCIG).  The final sections report the real-robot evaluation protocol and grounding diagnostics.

\section{Trajectory-Preserving Observation Synthesis}
\label{sec:synthesis}

\subsection{Source Representation and Temporal Sampling}

The reported training collection contains 150 successful source episodes.  Each episode contains a fixed third-person RGB video and a time-aligned HDF5 trajectory.  The trajectory stores seven Franka joint positions and one gripper coordinate per control step.  Only the third-person stream is edited.  The wrist stream and image arrays stored inside HDF5 are not used for training.

Editing every control frame is unnecessary and costly.  We therefore take every sixth video frame, resize it to $512\times512$, and record the exact mapping \[ k\longmapsto t_k, \] where $k$ is the index in the edited video and $t_k$ is the corresponding index in the original trajectory.  The image editor produces $1024\times1024$ PNG outputs.  Subsequent alignment operates at $512\times512$, and dataset conversion produces the $256\times256$ observations consumed by the policies. The sparse visual sampling never changes the action sampling rate; action chunks are reconstructed from the original HDF5 sequence as described in Sec.~\ref{sec:action-alignment}.

\subsection{Visual-Anchor Replacement}

We use GPT-image-2 as the image editor.  The first input is the robot observation and the remaining input is an object reference image when a reference is available.  The editor is instructed to preserve the robot, camera viewpoint, illumination, perspective, object pose, and background.

The implementation uses a two-pass canonicalization procedure.  First, the red source cube is changed to a Klein-blue cube at the same pose and scale.  Second, the canonical blue cube and plate are replaced with the target object and basket. This intermediate canonical anchor makes the replacement target unambiguous and reduces residual source-color leakage.  The semantic constraints of the prompts are summarized in Tab.~\ref{tab:edit-prompts}; the complete templates are provided in Sec.~\ref{sec:prompts}.

\begin{table}[t]
\centering
\small
\setlength{\tabcolsep}{4pt}
\begin{tabular}{p{0.20\columnwidth}p{0.70\columnwidth}}
\toprule
\textbf{Pass} & \textbf{Required constraints}\\
\midrule
Canonicalize & Replace only the red cube by an equal-size, equal-pose
Klein-blue cube; preserve gripper, plate, and background.\\
Retarget & Replace the canonical cube by the reference target object and the
plate by a basket at the original locations; preserve robot and background.\\
Distractor & Replace a spatial marker by the specified distractor; preserve
the target, robot, basket, viewpoint, lighting, and perspective.\\
\bottomrule
\end{tabular}
\caption{Semantic constraints used in the image-editing prompts.}
\label{tab:edit-prompts}
\end{table}

\subsection{Spatially Controlled Distractor Placement}

Distractor augmentation must preserve the demonstrated target and must not introduce an unavoidable collision.  We therefore select marker locations using the source anchor and an estimated free-table region rather than asking the editor to choose an unconstrained location.

\paragraph{Anchor estimation.}
For each episode, the red source cube is detected in up to the first eight frames.  RGB pixels are classified using a fixed red-color predicate after normalizing intensities to $[0,1]$.  The mask is dilated with an $11\times11$ kernel, the largest connected component is retained, and its bounding box is computed.  Coordinate-wise medians over the detected frames give a stable episode-level anchor.  The anchor is scaled from the $512\times512$ source frame to the current editing canvas.

\paragraph{Free-table estimation.}
The table color is estimated from the central portion of the bottom image band. Pixels within a fixed color-distance threshold of the median table color form the initial mask.  Morphological opening and closing remove noise, after which only the largest connected component is retained.  A distance transform estimates the clearance of each tabletop pixel from the robot, existing objects, basket, and image boundary.

\paragraph{Placement and language.}
A candidate is searched in one of four image-plane directions relative to the target anchor: left, right, front, or back.  ``Front'' is increasing image $y$ and ``back'' is decreasing image $y$.  Candidates must lie inside the free-table mask, remain far enough from non-table pixels, stay inside the image, and avoid the extreme front edge.  Sampling is deterministic given the global seed, target object, episode, distractor type, and frame index, but varies across frames to increase spatial diversity.

For a same-class distractor, the instruction includes a direction that identifies the demonstrated target.  For example, if the distractor marker lies to the left of the anchor, the target is described as the right object.  For a cross-class distractor, the object noun already disambiguates the target, so the canonical object-conditioned instruction is retained.

\begin{table}[t]
\centering
\small
\setlength{\tabcolsep}{4pt}
\begin{tabular}{lc}
\toprule
\textbf{Key setting} & \textbf{Value}\\
\midrule
Frames used for episode anchor & up to 8\\
Morphological kernel & $11\times11$\\
Candidate search directions & 4\\
\bottomrule
\end{tabular}
\caption{Key settings for spatially controlled distractor placement.}
\label{tab:placement-parameters}
\end{table}

\begin{algorithm}[t]
\caption{Spatially Controlled Distractor Insertion} \label{alg:distractor} \begin{algorithmic}[1]
\REQUIRE Source frames $\{o_k^s\}$, target-edited frames
$\{\widehat{o}_k^t\}$, target class $c_t$, distractor class $c_d$
\STATE Detect the source cube in up to eight early frames
\STATE Aggregate detections to obtain episode anchor $b$
\FOR{each edited frame $\widehat{o}_k^t$}
    \STATE Estimate table mask $M_k$ and clearance field $D_k$
    \STATE Seed the sampler with episode, class, and frame identifiers
    \STATE Randomize the order of left/right/front/back directions
    \STATE Collect points $q$ satisfying table, clearance, edge, and front constraints
    \IF{no feasible point exists}
        \STATE Do not create a distractor sample for this frame
    \ELSE
        \STATE Sample $q$ and render a high-saturation marker at $q$
        \STATE Replace the marker with class $c_d$ using the image editor
        \IF{$c_t=c_d$}
            \STATE Add the direction opposite to $q-b$ to the target instruction
        \ELSE
            \STATE Use the canonical instruction for $c_t$
        \ENDIF
    \ENDIF
\ENDFOR
\end{algorithmic}
\end{algorithm}

\section{Reality-Consistent Observation Refinement}
\label{sec:refinement}

\subsection{Interaction-Stage Inference}

The physics filter receives an explicit stage label derived from the recorded gripper signal.  The open and closed states are separated by the midpoint between the episode minimum and maximum gripper values.  The first open-to-closed transition defines grasping, and the first later closed-to-open transition defines release.  We use five labels:
\begin{itemize}
\item \textit{pre-grasp}: before the transition into the closed state; \item \textit{grasping}: the frame immediately before and the frame at closure; \item \textit{grasped}: closed-gripper transport; \item \textit{releasing}: the frame immediately before and the frame at reopening; \item \textit{released}: observations after reopening.
\end{itemize}
This rule depends only on recorded proprioception and therefore does not infer a stage from the potentially incorrect generated image.

\subsection{Physics-Consistency Filter}

Seed-2.0-Pro receives the edited frame, task description, and stage-specific context.  It returns a structured decision containing a Boolean rejection flag, a reason type, severity, and a short explanation.  Frames are rejected for the following clear inconsistencies:
\begin{enumerate}
\item the object is already attached to the gripper during pre-grasp; \item the object or basket intersects the robot geometry; \item the target is duplicated, ghosted, or missing; \item the target floats without support before grasping or after release; \item the object--gripper or object--basket relation contradicts the recorded interaction stage.
\end{enumerate}
Normal contact and occlusion are not rejection criteria.  API failures are logged separately rather than automatically interpreted as physical failures.  The filter removes approximately 10\% of edited samples in the reported dataset. As stated in the main paper, manual verification gives 94\% precision for identifying invalid samples.

Conceptually, filtering precedes the use of aligned observations for policy training.  In the implementation, the screening job reads the aligned videos: the residual alignment changes low-level appearance but not geometry or stage, and screening the exact frames later consumed by the policy avoids retaining an alignment-induced artifact.  In either ordering, a rejected frame and its associated action label are removed together.

\subsection{Residual U-Net for Edit-to-Real Alignment}

The alignment network is a lightweight three-level U-Net with base width 16. Each block contains two $3\times3$ convolutions, GroupNorm, and ReLU.  The encoder widths are 16, 32, and 64; the bottleneck width is 64.  Transposed convolutions and skip connections form the decoder.  A $1\times1$ output convolution predicts an RGB residual, which is added to the input and clipped to $[0,1]$.

Training pairs are produced through red$\rightarrow$blue$\rightarrow$red round-trip edits as defined in the main paper.  The red-anchor mask is used only in the training loss; no mask or detector is required when the trained U-Net is applied to target observations.  Inference is performed at $512\times512$.

A fixed alignment model is used for each episode to preserve temporal consistency.  The alignment model is object-agnostic and is applied to all target classes and distractor-augmented observations.

\section{Prompt Templates}
\label{sec:prompts}

This section reports the prompts used by the two foundation-model components. Square-bracketed fields are substituted at run time.  The MLLM filter and distractor-replacement prompts below follow the English implementation strings. The anchor-replacement implementation used Chinese prompts; for readability in the English supplement, we provide faithful English translations that preserve all constraints and placeholders.

\subsection{MLLM Physics-Filter Prompt}

The filter attaches one image before the text prompt.  The image is encoded as JPEG with quality 90 and its longest side limited to 1024 pixels.  The placeholders \texttt{[OBJECT]} and \texttt{[PHASE\_HINT]} are filled for every frame.  The complete prompt is:

\begin{lstlisting}
<image 1> One frame from a robot-arm video of
"put the [OBJECT] into the basket".
Phase context: [PHASE_HINT]

Judge whether this frame should be SKIPPED for training
due to either:
  A. early_object: the [OBJECT] appears on/inside/attached
     to the gripper BEFORE the gripper has actually grasped
     it (only meaningful for pre_grasp phase);
  B. physics: the [OBJECT] clips THROUGH the arm/gripper,
     has visible ghosting/duplicates, or floats unsupported
     in mid-air with no support;
A normal grasp (gripper touching surface) or pure occlusion
is NOT a problem. Only flag clear, geometrically/physically
impossible cases.

Answer STRICTLY as a single-line JSON on the last line,
no extra text:
Answer: {"skip": true/false,
         "reason_type":
         "early_object|clipping|ghosting|floating|none",
         "severity": "none|minor|severe",
         "reason": "short why"}
\end{lstlisting}

The stage-dependent \texttt{[PHASE\_HINT]} is selected according to the interaction stage:

\begin{table}[t]
\centering
\small
\setlength{\tabcolsep}{5pt}
\begin{tabular}{p{0.18\columnwidth}p{0.72\columnwidth}}
\toprule
\textbf{Stage} & \textbf{Phase hint} \\
\midrule
pre-grasp &
The robot has not grasped the [OBJECT] yet. The gripper is open and
approaching. The [OBJECT] should remain on the table, not on, inside, or
attached to the gripper. \\

grasping &
The gripper is closing on the [OBJECT]. \\

grasped &
The gripper is closed and holding the [OBJECT]. \\

releasing &
The gripper is opening to release the [OBJECT] into the basket. \\

released &
The [OBJECT] has been released and should be inside the basket. \\
\bottomrule
\end{tabular}
\caption{Stage-dependent phase hints provided to the physics-consistency filter.}
\label{tab:phase-hints}
\end{table}

The response parser first searches for a fenced JSON object, then for an \texttt{Answer: \{...\}} object, and finally for the last JSON-like object in the response.  A frame is rejected only when the parsed \texttt{skip} field is true. Unparseable responses are recorded as API errors rather than physical failures.

\subsection{GPT-Image-2 Anchor-Replacement Prompts}

\paragraph{Source-anchor canonicalization.}
The first editing pass uses only the source observation:

\begin{lstlisting}
Replace the red cube in the image with a Klein-blue cube
of exactly the same size and at exactly the same position.
Only change the cube's color. Do not change its shape, size,
position, or orientation. Do not change anything else in the
image, including the robot gripper, plate, and background.
\end{lstlisting}

\paragraph{Object and destination replacement.}
The second pass receives the canonicalized observation followed by the target object reference image \texttt{object.png}.  The combined template used for the reported target tasks is:

\begin{lstlisting}
While preserving the lighting and perspective of the original
image, replace the Klein-blue cube that is about to be grasped
or has already been grasped with the [OBJECT] shown in
object.png. At the same time, replace the plate with a
[CONTAINER]. Keep the container at the same location as the
original plate. Do not change the robot gripper or background.
\end{lstlisting}

The implementation also supports object-only and container-only edits:

\begin{lstlisting}
[Object only]
While preserving the lighting and perspective of the original
image, replace the Klein-blue cube that is about to be grasped
or has already been grasped with the [OBJECT] shown in
object.png. Replace only the Klein-blue cube and preserve the
object orientation. Do not change the robot gripper or
background.

[Container only]
While preserving the lighting and perspective of the original
image, replace the plate with a [CONTAINER]. Keep the container
at the same location as the original plate. Do not change the
robot gripper, manipulated object, or background.
\end{lstlisting}

For the reported experiments, \texttt{[OBJECT]} is instantiated as lemon, banana, or yellow duck, and \texttt{[CONTAINER]} is basket.  The prompt does not request a new robot pose or a new object location; those constraints are essential for retaining the original action label.

\subsection{GPT-Image-2 Distractor-Replacement Prompts}

After constrained placement, the input observation contains a small high-saturation yellow marker.  The object descriptions supplied to the editor are \texttt{realistic banana}, \texttt{realistic lemon}, and \texttt{yellow rubber duck toy}.  Same-class and cross-class distractors use different templates.

\paragraph{Same-class distractor.}

\begin{lstlisting}
Replace the small bright yellow circular dot with a SECOND
[DISTRACTOR]. The new [DISTRACTOR] should look natural and
match the lighting, size, and perspective of the scene. Place
it exactly where the yellow dot was. Do NOT change the existing
object that is already in the scene. Keep the basket, the robot
arm, the table, and the background exactly as they are. Do NOT
modify anything except replacing the yellow dot.
\end{lstlisting}

These image-editing prompts are distinct from the language instructions used to train the VLA.  After image generation, the training instruction is either \texttt{put the [OBJECT] into the basket} for a cross-class distractor or \texttt{pick up the [DIRECTION] [OBJECT] and put it into the basket} for a same-class distractor.

\subsection{Image-Editing API Configuration}

For both anchor replacement and distractor insertion, the image-editing request uses \texttt{model="gpt-image-2"}, \texttt{size="1024x1024"}, \texttt{quality="low"} as the pipeline default, and \texttt{output\_format="png"}.  Anchor replacement passes the observation and, when applicable, the reference object image as a list of input files. Distractor insertion passes the marked observation as its single input image. The returned base64 PNG is decoded without an additional lossy image conversion.

\section{Action and Observation Alignment}
\label{sec:action-alignment}

\subsection{Precomputed High-Frequency Action Chunks}

Let $t_k$ be the original control index associated with edited frame $k$.  For action horizon $H$, the stored label is \[ \mathbf{A}_k = \left[ \mathbf{a}_{t_k}, \mathbf{a}_{t_k+1},\ldots, \mathbf{a}_{t_k+H-1} \right]. \] If $t_k+j$ exceeds the episode length, the final action is repeated.  This last-value padding avoids introducing an artificial zero command at the episode boundary.

All reported experiments use $H=20$ and an eight-dimensional action representation: seven absolute joint positions followed by the gripper channel. The state has the same dimensionality.  For OpenVLA-OFT, the $20\times8$ chunk is flattened in RLDS and restored before action-head supervision.  Runtime future-window construction is disabled because actions are already chunked. For $\pi_0$ and $\pi_{0.5}$, the $20\times8$ array is stored directly in the LeRobot dataset.

\subsection{Gripper Handling}

OpenPI training retains the continuous gripper value.  OpenVLA-OFT uses a binary gripper state.  The first state is initialized by a $0.04$ opening threshold; subsequent states change only when the frame-to-frame gripper delta exceeds $0.005$, and otherwise retain the preceding binary state.  Joint positions are not differenced.  These conventions are applied consistently to state and action chunks.

\subsection{Why Video-Adjacent Actions Are Incorrect}

Edited frames are sparse observations of a dense control trajectory.  Using the next $H$ edited frames would span approximately $6H$ original control steps and would make the action horizon depend on the visual subsampling interval. Precomputing chunks at $t_k$ preserves the physical duration and order of the source control sequence and is therefore necessary for trajectory-preserving augmentation.

\section{DCIG Implementation}
\label{sec:dcig}

\subsection{Stage-Wise Counterfactual Sampling}

Each positive training item receives one counterfactual instruction.  The image, state, and positive action chunk are unchanged.  Only the language input to the compatibility branch is replaced. For pre-grasp frames, the absent class is selected from $\{\text{banana},\text{lemon},\text{duck}\}$ after removing all classes visible in the scene.  For later frames, a different target class is selected from the current batch.  If no cross-class item is available, the absent-class rule is used as a fallback.  Sampling is deterministic as a function of the training step and within-batch index.

\begin{table}[t]
\centering
\small
\setlength{\tabcolsep}{4pt}
\begin{tabular}{p{0.20\columnwidth}p{0.31\columnwidth}p{0.39\columnwidth}}
\toprule
\textbf{Stage} & \textbf{Negative object} & \textbf{Reason}\\
\midrule
Pre-grasp & an object absent from the current scene &
Either visible object can still be physically grasped, so a visible distractor
instruction would be ambiguous.\\
Grasping and later & a different target class sampled from the batch &
The observed contact and subsequent trajectory already establish the
manipulated object, making the other instruction contradictory.\\
\bottomrule
\end{tabular}
\caption{Counterfactual instruction construction used in the final DCIG
experiments.}
\label{tab:stage-negatives}
\end{table}

\subsection{Architecture-Specific Compatibility Heads}

\paragraph{$\pi_0$ and $\pi_{0.5}$.}
The vision--language prefix is processed without the action suffix.  Valid prefix tokens are mean-pooled and passed through a two-layer MLP: \[ s=g_\phi(h)=W_2\,\mathrm{GELU}(W_1h+b_1)+b_2, \] with a hidden width of 64 and scalar output.  The positive action loss is the native flow-matching loss.  Negative instructions are evaluated by the prefix and score head; their action energy is detached and recorded only as a diagnostic.

\paragraph{OpenVLA-OFT.}
Because OpenVLA-OFT is causal and image tokens precede text tokens, raw visual patch hidden states do not yet contain the instruction.  The compatibility feature therefore pools valid observation-and-instruction hidden states while explicitly excluding teacher-forced action tokens, the stop token, and padding. A $4096\rightarrow64\rightarrow1$ MLP produces the score.  The native positive action objective is L1 regression.  Negative-action predictions are detached and used only to monitor whether instruction discrimination transfers through the shared backbone.

\subsection{Final Objective and Hyperparameters}

The final training objective combines the standard VLA loss on the positive instruction--action pair with a compatibility loss: \[ \mathcal{L} =\mathcal{L}_{\mathrm{VLA}}^{+} +\lambda\mathcal{L}_{\mathrm{DCIG}}. \] For each positive pair, we sample one counterfactual instruction and optimize the following single-negative InfoNCE objective: \[ \mathcal{L}_{\mathrm{DCIG}} =-\frac{1}{B}\sum_i \log \frac{\exp(s_i^+/\tau_c)} {\exp(s_i^+/\tau_c)+\exp(s_i^-/\tau_c)}. \] Here, $s_i^+$ and $s_i^-$ are the compatibility scores for the positive and counterfactual instructions, respectively, and $\tau_c$ is the contrastive temperature.  We use the same configuration for all three architectures: \[ \lambda=0.5,\qquad \tau_c=1.0,\qquad K=1, \] with a score-head hidden width of 64.  These are the settings used by the final checkpoints evaluated in the triple-object experiments.

The two losses follow deliberately different gradient paths. $\mathcal{L}_{\mathrm{VLA}}^{+}$ updates the policy using only the positive instruction, whereas $\mathcal{L}_{\mathrm{DCIG}}$ updates the compatibility head and the shared vision--language backbone.  Counterfactual action predictions are excluded from the training objective, and their action energies are detached before logging; consequently, the contrastive loss does not directly optimize the action output head on negative instructions.

We monitor this decoupling with two ranking accuracies: \begin{align}
\mathrm{Acc}_{\rm score}
&=\mathbb{E}\!\left[\mathbf{1}(s^+>s^-)\right],\\
\mathrm{Acc}_{\rm action}
&=\mathbb{E}\!\left[\mathbf{1}(E^+<E^-)\right].
\end{align} Here, $E^+$ and $E^-$ are the architecture-specific action-prediction errors under the positive and counterfactual instructions, evaluated against the same ground-truth action.  $\mathrm{Acc}_{\rm score}$ measures whether the compatibility head ranks the matched instruction higher. $\mathrm{Acc}_{\rm action}$ is diagnostic only: it measures whether the matched instruction also produces a lower action error, indicating that instruction-discriminative information is reflected in the action pathway without directly training the action output head on counterfactual examples.

\subsection{Training-Time and Inference-Time Paths}

The score head is registered as a trainable module before optimizer construction, so it is included in distributed training and checkpoints. LoRA freeze filters explicitly leave the new score-head parameters trainable. At deployment, neither counterfactual inputs nor compatibility scores are computed.  The score head is discarded, and inference uses the unmodified positive VLA path.

\section{Policy Training Details}
\label{sec:training}

\begin{table*}[t]
\centering \small \setlength{\tabcolsep}{5pt} \begin{tabular}{lccc}
\toprule
\textbf{Setting} & $\boldsymbol{\pi_0}$ & $\boldsymbol{\pi_{0.5}}$ & \textbf{OpenVLA-OFT}\\
\midrule
Initialization & $\pi_0$ base & $\pi_{0.5}$ base & OpenVLA 7B\\
Trainable adaptation & VLM/expert LoRA & VLM/expert LoRA & LoRA\\
LoRA rank & implementation default variants & implementation default variants & 32\\
Action representation & $20\times8$ & $20\times8$ & $20\times8$ restored from flat RLDS\\
Global batch size & 32 & 32 & 8 or 16, depending on GPU count\\
Training steps & 30,000 & 30,000 & 30,000\\
Optimizer & AdamW & AdamW & official OpenVLA-OFT configuration\\
Peak learning rate & $2.5\times10^{-5}$ & $2.5\times10^{-5}$ & $5\times10^{-4}$\\
Warmup / decay & 1k warmup, cosine to $2.5\times10^{-6}$ & same & decay begins at 15k\\
Gradient clipping & global norm 1.0 & global norm 1.0 & official OpenVLA-OFT setting\\
Image augmentation & model preprocessing & model preprocessing & enabled\\
Checkpoint interval & 5,000 steps & 5,000 steps & 5,000 steps\\
DCIG head & prefix width$\rightarrow64\rightarrow1$ &
prefix width$\rightarrow64\rightarrow1$ & $4096\rightarrow64\rightarrow1$\\
\bottomrule
\end{tabular} \caption{Training settings used for the reported experiments.  OpenPI uses AdamW with $(\beta_1,\beta_2)=(0.9,0.95)$, $\epsilon=10^{-8}$, and negligible $10^{-10}$ weight decay.} \label{tab:training-details}
\end{table*}

We initialize the policies from the corresponding $\pi_0$, $\pi_{0.5}$, and OpenVLA checkpoints~\cite{black2024pi_0, intelligence2025pi_,kim2025fine}.  All models are trained for the same number of optimizer steps.  Dataset-specific normalization statistics are recomputed after every conversion or mixture change.  For OpenPI LoRA runs, exponential moving average is disabled, matching the low-memory fine-tuning path.  OpenVLA-OFT uses one RGB image, proprioception, L1 action regression, image augmentation, a shuffle buffer of 100,000, and no diffusion or FiLM action head.

Training and conversion are kept separate.  Both LeRobot and RLDS datasets are materialized and verified before training.  This avoids changing action-chunk semantics or instruction metadata inside an architecture-specific data loader.

\section{Real-Robot Evaluation Protocol}
\label{sec:evaluation}

\subsection{Hardware and Observations}

Experiments use a Franka Research 3 and a fixed third-person monocular camera. Real demonstrations are collected using a SpaceMouse.  Policy inputs contain the third-person image and robot state in the same convention used at training time. The compatibility head is absent at deployment.

\subsection{Single-Object Evaluation}

We use 12 initial grasp positions for lemon and yellow duck and 16 for banana. Object and basket placements are varied within the reachable workspace.  Each trial receives \[ r_{\rm single}\in\{0,0.5,1\}, \] where 0 denotes failure, 0.5 denotes successful grasp and transport near the basket without successful release, and 1 denotes successful placement.  The reported percentage is $100$ times the mean normalized trial score.

\subsection{Triple-Object Evaluation}

Banana, lemon, and yellow duck are arranged in a row.  All six object orders are tested with each of the three object-specific instructions, yielding 18 trials per model and training setting.  This evaluation is out-of-distribution because training scenes contain at most two candidate objects.

Progress is scored as \[ r_{\rm triple}\in\{0,0.25,0.5,0.75,1\}, \] corresponding to failure, approaching, grasping, transporting, and placing the instructed object.  The reported task score is $100$ times the mean normalized progress score.  Target-object discrimination is evaluated separately as the fraction of trials in which the object selected during approach/grasp matches the instruction.  Separating these metrics distinguishes semantic selection from downstream execution quality.

\subsection{Grounding Diagnostics}

We use two complementary diagnostics to examine whether the instruction changes which visual evidence supports the predicted action.  For Instruction-to-Patch Attention Mapping (IPAM), let $A^{\ell,h}_{q,p}$ denote the attention from instruction token $q$ to image patch $p$ at layer $\ell$ and head $h$.  After excluding padding and special tokens, we average over a fixed set of layers $\mathcal{L}$, heads $\mathcal{H}$, and instruction tokens $\mathcal{Q}$: \[ \bar A_p = \frac{\sum_{\ell\in\mathcal{L}}\sum_{h\in\mathcal{H}} \sum_{q\in\mathcal{Q}} A^{\ell,h}_{q,p}} {|\mathcal{L}|\,|\mathcal{H}|\,|\mathcal{Q}|}. \] For OpenVLA-OFT, the 256 patch scores are reshaped to a $16\times16$ grid, min--max normalized, and bicubically upsampled for visualization.  We keep the same layer and head selection when comparing training variants.  IPAM therefore shows where instruction tokens attend, but is treated as a qualitative localization diagnostic rather than a causal attribution.

Patch-to-Action Contribution Analysis (PACA) complements attention with the visual contribution to the action readout.  For each frame and instruction, we aggregate the nonnegative contribution magnitude $c_p$ of patch $p$ over the selected readout sites and normalize it across all $P$ patches: \[ w_p=\frac{c_p}{\sum_{j=1}^{P}c_j}. \] The annotated target region is rasterized onto the same patch grid, producing the target patch set $\mathcal{R}$.  Its area-normalized absolute enrichment is \[ E_{\rm abs} = \frac{\sum_{p\in\mathcal{R}} w_p}{|\mathcal{R}|/P}. \] Thus $E_{\rm abs}=1$ is the uniform-contribution baseline, values above one indicate target-region enrichment, and values below one indicate under-representation relative to area.

To isolate instruction-dependent grounding in a scene containing $C$ candidate objects, we additionally subtract the mean contribution assigned to the same region under all candidate instructions: \[ E_{\rm rel}^{(c)} = \frac{\displaystyle \sum_{p\in\mathcal{R}_c} w_p^{(c)} -\frac{1}{C}\sum_{c'=1}^{C} \sum_{p\in\mathcal{R}_c}w_p^{(c')}} {|\mathcal{R}_c|/P}. \] Here, a positive value means that instruction $c$ increases action-relevant evidence inside its own target region relative to the instruction-averaged baseline; a negative value indicates suppression.  Reported scores are averaged over frames, target instructions, and evaluation scenes.  Region annotations are used only for the final scoring step, not to construct either attention or contribution maps.  Together, IPAM and PACA reveal localization and instruction-conditioned action evidence, while real-robot target selection remains the behavioral test.

\end{document}